%% file: main.tex
\documentclass[10pt,letterpaper]{article}
\usepackage{preprint}
\input{title.tex}
\input{authors.tex}
\SetPaperAuthors
\begin{document}
\cover{\ShortTitle\\[1pt] \Subtitle}
\input{sections/00-abstract.tex}
\input{sections/01-introduction.tex}
\input{sections/02-evidence.tex}
\input{sections/03-design.tex}
\input{sections/04-disagreement.tex}
\input{sections/05-bounds.tex}
\input{sections/06-precision.tex}
\input{sections/07-partitions.tex}
\input{sections/08-progressive.tex}
\input{sections/09-batches.tex}
\input{sections/10-layout.tex}
\input{sections/11-schedules.tex}
\input{sections/12-dispatch.tex}
\input{sections/13-policy.tex}
\input{sections/14-baselines.tex}
\input{sections/15-kernels.tex}
\input{sections/16-latency.tex}
\input{sections/17-discussion.tex}
\input{sections/end-matter.tex}
\input{sections/references.tex}
\clearpage
\appendix
\input{sections/A-arithmetic.tex}
\input{sections/B-audit.tex}
\input{sections/C-reproducibility.tex}
\input{sections/D-timing.tex}
\end{document}

%% file: title.tex
\newcommand{\ShortTitle}{Smaller Classifiers, Same Decisions}
\newcommand{\Subtitle}{When Does Compression Save Work?}
\hypersetup{pdftitle={\ShortTitle},pdfsubject={\Subtitle}}

%% file: authors.tex
\PaperAuthor{Stanley Nwakamma}{stanleynwakamma@utexas.edu}{Independent Researcher}
\PaperAuthor{Rita Osi}{rco2117@columbia.edu}{Columbia University}
\PaperAuthor{Lucius Nwakamma}{lcn2120@columbia.edu}{Columbia University}

\PaperDate{}

%% file: sections/00-abstract.tex
\begin{absblock}
Small classifiers often make yes-or-no decisions inside software, for example whether a comment should be reviewed. Storing their weights with fewer bits saves memory but can change some decisions. One remedy is to decide with the compressed weights and to use the exact weights only when the answer is uncertain. We ask when this really saves work for linear classifiers. We compare three methods that never change a decision: a compressed copy with an error bound, reading the exact weights bit by bit until the answer is certain, and computing the exact answer while skipping zero inputs. We test them on 1,797 images of digits, 1,280 constructed requests and 998 social media comments. With four-bit weights, 48\% of the digit decisions need the exact weights, and every image has at least one such decision. Rechecking only the uncertain classifiers reads 13\% less weight data than using the exact weights alone. Rechecking all ten reads 38\% more. A tighter bound avoids some of the checks, but storing it costs more than it saves. In our timings on two virtual servers, skipping zero inputs with plain 32-bit weights was the fastest exact method. On the comments, reading bit by bit clearly beat packed exact weights with the same skipping only after the data had been removed from the processor cache. Keeping every decision also keeps every mistake. The exact classifier itself misses 186 of the 433 comments that annotators had labeled as hate speech. A compressed classifier should therefore first be compared with a simple exact one.
\end{absblock}


%% file: sections/01-introduction.tex
\section{Introduction}
Many programs use a small classifier to make a quick decision, for example whether a request should be reviewed before an image is made. A \emph{linear} classifier multiplies each input feature by a weight, adds the results and answers yes if the sum is zero or more. To save memory and time, the weights can be stored with fewer bits. This is called \emph{quantization}. It changes the sum slightly, and so it can change some answers. If the classifier has already been tested and approved, those changes put the approval in doubt.

There is a way to compress the weights and keep every answer. The program first computes the sum with the compressed weights, together with a limit on the error. If the error cannot change the sign, the answer is certain. If it can, the program computes the exact sum. This second step is called a \emph{fallback}. The practical question is how much work this saves once the fallbacks and the stored error limits are counted.

One image shows the difficulty. Suppose ten classifiers look at the same image. Most of the ten answers may be certain, but one uncertain answer can trigger a second pass through all ten. A tighter error limit avoids some of these passes, but it needs more stored data, and reading that data also takes time.

This paper makes four contributions.
\begin{enumerate}
\item We measure how often compression changes a decision and how often a certain answer is available, for three tasks and several bit widths (Sections~\ref{sec:changes} to~\ref{sec:seeds}).
\item We study a second method that needs no compressed copy. It reads the exact weights one bit position at a time and stops when the sign is certain (Sections~\ref{sec:prefix} to~\ref{sec:dp}).
\item We calculate the smallest storage for a tighter error limit and show that it costs more than it saves on all our workloads (Sections~\ref{sec:dispatch} and~\ref{sec:compare}).
\item We time compiled programs, including a simple exact program that skips zero inputs, which turned out to be the one to beat (Sections~\ref{sec:kernels} and~\ref{sec:latency}).
\end{enumerate}
We also ask what exactness is worth (Section~\ref{sec:policy}). A method that always keeps the original answer also keeps the original mistakes.

%% file: sections/02-evidence.tex
\section{Related work and scope}\label{sec:scope}
\subsection{Which decision must be preserved?}
Quantized safety classifiers provide a practical motivation. Llama Guard 3-1B-INT4, for example, targets compact moderation of human--AI conversations \citep{guard}. Such a model involves representations, multiple layers and contextual judgments. Here we isolate a smaller problem that can arise at the end of a pipeline. Two implementations receive identical features and must agree on one threshold decision. We do not test that model or assume that an upstream encoder is unaffected by compression.

Selective classification studies the trade-off between coverage and risk when a classifier can abstain \citep{selective}. In this study deferral invokes a specified numerical calculation. No external reviewer supplies a correct label. We therefore report disagreement with the reference separately from error against labels. Even an implementation with perfect agreement inherits every reference mistake.

\subsection{Correction and progressive evaluation}
CoMPAQt studies consistency with floating-point neural network classifications and develops confidence bounds using verification, including a correction procedure with increasing precision \citep{compaqt}. Our target is an integer dot product fixed after fitting. Knowledge of the current input allows a direct arithmetic interval without a neural-network verification problem. The target is narrower, and its interpretation changes if the floating-point model and the integer reference differ.

ProgressiveNN uses most-significant-bit-first accumulation to vary computation with one parameter set \citep{prog}. BitFair examines learned early termination and bit ordering for bit-serial inference \citep{bitfair}. These precedents motivate separate questions about the order of computation, the evidence needed to stop and the price of checking.

Early sign determination has its own history in neural-network accelerators. In its exact mode, SnaPEA orders weights by sign so that a convolution feeding a rectifier can stop once its output is certain to be zero, without changing the result \citep{snapea}. ComPEND also prunes computation by detecting negative outputs early \citep{compend}. For networks with binary activations, \citet{luquet} stop accumulating once the sign is predictable from training data and accept a small loss of accuracy. Block-max indexes in document retrieval store an upper bound for each block and skip blocks that cannot affect the exact answer \citep{blockmax}. Our cap bound uses block maxima in a similar way.

The arithmetic of our bit planes is older still. Bit-sliced database indexes compute sums from the population counts of intersected slices \citep{oneil}, and BitWeaving stops scanning a segment of such slices once its comparisons are settled \citep{bitweaving}. Adaptive geometric predicates do only as much work as a correct sign requires \citep{shewchuk}. Here one comparison covers a weighted sum over all coordinates, so the contribution of the unread bits grows with the input mass.

We therefore make no priority claim for progressive arithmetic, early sign determination or block bounds. What we add is a bound on the effect of discarded weight bits, the exact value of a feature cap within that bound, and a comparison against simple exact loops on the same workloads.

\subsection{Contribution and experimental boundaries}
We compare two exact ways to evaluate a binary head under a common accounting convention. The first uses a separate quantized copy and residual bounds. A second bound shows exactly how much information a feature cap adds when only block masses are used to bound residuals. The second implementation reuses the leading planes of the exact reference. We derive an optimal schedule of prefix checks for an empirical depth distribution and test its transfer when target vocabulary changes.

The first two workloads isolate head sharing and a vocabulary shift. An additional moderation workload uses externally labeled social media comments from ETHOS \citep{ethos}. It lets us ask whether deferring to a higher-precision head changes the number of missed referrals or unnecessary reviews on independently collected text. We use the binary dataset, without inferring user intent or any property of a generated image.

\subsection{How the paper is organized}
Sections~\ref{sec:traffic}--\ref{sec:dp} count logical reads or abstract operations. Section~\ref{sec:dispatch} changes the unit of service to an entire ten-head call and prices the extra information required for sharp bounds. Sections~\ref{sec:policy}--\ref{sec:latency} evaluate the moderation workload, a margin baseline and native implementations. The runtime experiment includes a sparse, uncompressed reference. A comparison with only a dense bit decoder would give a different impression of the best implementation.

The digit and constructed request experiments preceded the analysis of errors by class, the metadata calculation, ETHOS and the CPU study. These extensions are exploratory. The two main timing runs use the same virtualized host, and we repeated them on a second one. The results are costs on the listed workloads and decisions under the specified label conventions.

%% file: sections/03-design.tex
\section{Data and classifiers}\label{sec:design}
This section describes the first two workloads and the exact classifier whose decisions must be kept. We call it the \emph{reference}, and we call one linear classifier a \emph{head}.

\subsection{Digits and neutral editing requests}
We use the 1,797 examples in \file{load_digits} from scikit-learn 1.8.0 \citep{sklearn,digits}. Each example has 64 counts in $[0,16]$. This collection is the test subset of the original UCI dataset. We repartition it internally and claim no result on the original train/test protocol. Five shuffled stratified folds use seed 177 and the ten original labels. Each fold trains ten one-versus-rest heads. The 17,970 held-out decisions share 1,797 examples. We evaluate binary routing, without taking an argmax over the heads.

The request corpus crosses 20 human roles and 20 objects with eight actions and four sentence frames. For example, \emph{Please brighten the teacher.} is routed for review, whereas \emph{Please brighten the clock.} passes. We assign labels from the target noun list before feature extraction. The rule makes a controlled classification task. It encodes no judgment about harmfulness, identity or consent. No images are used for this task.

\key{Random} Five stratified folds with shuffling and seed 177 divide individual requests. Different sentences naming the same noun can appear on both sides.

\key{Nouns} Five fixed folds each hold out four roles and four objects, including all 32 sentences per noun. The two designs reuse the same 1,280 strings. Each string is represented by 512 binary hashed features from within-word character 3-grams and 4-grams. We use \file{char_wb}, lowercasing, no sign alternation and no normalization. Feature collisions are possible.

\subsection{Reference definition}
Each head is a class-balanced logistic regression with L2 penalty, $C=1$, an unpenalized intercept, L-BFGS, tolerance $10^{-8}$ and at most 3,000 iterations. We fit on the training fold only. Multiply the coefficients and intercept by $2^{16}$ and round to nearest integer with ties to even to obtain $w$ and $b$. With integer features $x$, the target score and decision are
\begin{equation}\label{eq:score}
 R(x)=b+\sum_{j=1}^d w_j x_j,\qquad D(x)=\mathbf{1}\{R(x)\geq 0\}.
\end{equation}
The 60 initial primary heads and 100 additional heads in Section~\ref{sec:seeds} show no sign differences between the fitted and integer scores on their held-out rows. The guarantee concerns $D$ on arbitrary admissible inputs. Agreement with the fitted model is an observation on tested rows.

\numbersTable{ref}{Out-of-fold reference decisions. Positive means the specified digit or a human role. Balanced accuracy (BA) averages pooled sensitivity and specificity.}{lrrrrrrrr}{Task&Decisions&Positive&TP&FN&TN&FP&Correct&BA (\%)}{reference}

The five additional ETHOS fits use the same objective and rounding in Section~\ref{sec:policy}. The near-perfect random split conceals weak transfer to new nouns. On the latter split the reference misses 332 of the 640 requests that the constructed rule would route. This limits what decision preservation can accomplish.

%% file: sections/04-disagreement.tex
\section{How often does compression change a decision?}\label{sec:changes}
We first use the compressed weights alone, with no fallback, and count the decisions that change.

\subsection{Quantization and the direction of a flip}
For weight precision $k$ let $M=2^{k-1}-1$. We use a single positive integer step per fitted head, symmetric codes and the original integer intercept. Define
\begin{equation}\label{eq:round}
 s=\max\{1,\lceil\|w\|_\infty/M\rceil\},\quad
 q_j=\operatorname{sgn}(w_j)\left\lfloor |w_j|/s+\tfrac12\right\rfloor,\quad Z(x)=b+s q^\top x .
\end{equation}
Here half steps round away from zero. This is distinct from fixing the reference in Section~\ref{sec:design}. The choice of $s$ ensures $|q_j|\leq M$. A raw flip occurs when $\mathbf{1}\{Z\geq0\}\ne D$. In Table~\ref{tab:flips}, Missed counts a positive reference decision changed to negative and Extra counts the reverse. Table~\ref{tab:labels} instead compares both predictions to labels. Neither necessarily corresponds to a label error.

\numbersTable{flips}{Disagreements and label effects. Fixed counts mistakes corrected by restoring the reference. Lost counts correct raw predictions made wrong by that restoration. The last two columns count all correct predictions.}{lrrrrrrrr}{Task&Bits&Flips&Missed&Extra&Fixed&Lost&Raw&Reference}{transitions}

\subsection{Agreement and correctness give different rankings}
Because the labels are binary, exactly one of the two predictions is correct on every flip. If $F$ and $L$ count the fixed and lost predictions, then $F+L$ equals the number of flips and $F-L$ is the change in correct predictions after recovery. The digit heads gain 104 correct decisions at four bits but lose two at eight. The held-out noun heads lose 34 and seven respectively.

On the noun split the raw four-bit head routes $493-10+156=639$ requests compared with 493 for the reference. The constructed policy has 640 positives. A close match in totals does not imply a match in individual decisions. Of the 166 changed cases, 100 raw predictions happened to match the label. The full reference is correct on 763 of 1,280 and the four-bit approximation on 797. Section~\ref{sec:seeds} tests whether this ordering persists across other noun partitions.

\subsection{Why zero observed flips is an incomplete criterion}
On random requests, five-bit weights already have zero raw flips. That observation gives no certificate for future inputs. A correct implementation may still require fallback to resolve a wide interval. Conversely, an interval may sometimes prove a decision opposite to the raw sign. Our implementation uses the certified endpoint sign whenever it can and otherwise evaluates $R$. We record both kinds of correction. All observed raw flips in the main interval sweep and the additional noun splits fall into the uncertain region.

\subsection{Concentration across the digit tasks}
The four-bit changes are concentrated in a few heads. The digit-eight task alone accounts for 129 of 260 changes and 1,747 of 8,699 extrema deferrals at block size 16. On the digit-two task the same rule defers 274 decisions despite zero raw changes. Each task has 1,797 decisions. Reporting only the pooled frequency would obscure both the concentration of disagreements and the cost of certifying a task on which rounding happened to preserve every decision.

%% file: sections/05-bounds.tex
\section{When is the compressed answer certain?}\label{sec:bounds}
Rounding a weight leaves a small remainder, called the residual. We store limits on the residuals for blocks of weights and use them to tell when the sign of the exact sum is certain.

\subsection{Bounds from residual extrema}
Partition the features into consecutive blocks $G$ of $g$ coordinates. Write $r_j=w_j-sq_j$, $m_G=\sum_{j\in G}x_j$ and $r_G^-,r_G^+$ for the smallest and largest residuals in a block. When $x_j\geq0$,
\begin{equation}\label{eq:extrema}
 L=Z+\sum_G m_G r_G^-\ \leq\ R\ \leq\ Z+\sum_G m_G r_G^+=U.
\end{equation}
Indeed, multiply each residual inequality by $x_j$ and sum. If $L\geq0$ return one. If $U<0$ return zero. Otherwise compute $R$. A zero upper endpoint with a negative lower endpoint requires fallback because the reference routes at equality. Refining a partition can only raise $L$ and lower $U$.

\subsection{A sharp bound with a coordinate cap}
Suppose $x_j\in\{0,\ldots,C_x\}$. In each block, sort the residuals $r_{(1)}\leq\cdots\leq r_{(g)}$. Write $m_G=aC_x+t$ with $0\leq t<C_x$. The minimum residual contribution consistent with just that mass and cap is
\begin{equation}\label{eq:cap}
 C_x\sum_{i=1}^{a}r_{(i)}+t\,r_{(a+1)}.
\end{equation}
Omit the last term at $t=0$. Reverse the order for the maximum. Moving a unit from a larger residual to an unfilled position with a smaller residual cannot increase the sum. Repetition attains the displayed allocation. This proves sharpness with respect to block mass and the cap. Conditioning also on the exact quantized dot product could tighten it further. We use the two formulas to bound the residual and then add the observed $Z$.

\numbersTable{screen}{Fallback at $g=16$. Half is a simpler and more cautious test that assumes half a rounding step of error for every weight. Extrema uses Eq.~\eqref{eq:extrema}. Capped uses Eq.~\eqref{eq:cap}. Rank and Final count remaining disagreements for margin ranking at the extrema budget and for certified recovery.}{lrrrrrrrr}{Task&Bits&Half (\%)&Extrema&\%&Capped&\%&Rank&Final}{screen}

Four-bit digit fallback falls by 3,645 decisions with the cap. The corresponding change on held-out nouns is only 21. The distinction matters for storage. Two residual extrema per block suffice for Eq.~\eqref{eq:extrema}. The capped evaluation uses sorted residuals, which may require the entire block. Its fallback rate is an information comparison. We do not charge it the smaller extrema representation.

\subsection{The unit of fallback matters}
Apply all ten digit heads to each image. At four bits, 238 images contain the 260 raw flips. At block size 16, every one of the 1,797 images needs fallback on at least one head, even though fewer than half of head decisions defer. At eight bits, 13 images contain 14 flips and 239 images need at least one fallback. A pipeline that reruns every head when any one is uncertain would rerun every image in the four-bit case. Section~\ref{sec:dispatch} compares both dispatch rules.

%% file: sections/06-precision.tex
\section{How many decisions stay uncertain?}\label{sec:precision}
More bits give smaller rounding errors and fewer fallbacks. We measure this for four to eight bits and compare the bound with a simple rule of thumb.

\subsection{Precision and fallback}
At a fixed block length of 16 we sweep every integer precision from four through eight. Each new precision requantizes the original weights. The grid points need not be nested. Raw disagreements and fallback decline across these pooled comparisons, but different grids can move an individual score in either direction.

\numbersTable{precision}{Raw flip counts and fallback percentages by task. E uses block extrema and C uses the coordinate cap. Each percentage uses all decisions for that task.}{rrrrrrrrrr}{&\multicolumn{3}{c}{Digits}&\multicolumn{3}{c}{Random}&\multicolumn{3}{c}{Nouns}\\\cmidrule(lr){2-4}\cmidrule(lr){5-7}\cmidrule(lr){8-10}Bits&Flips&E&C&Flips&E&C&Flips&E&C}{precision}

\fig{.96}{precision}{Fraction of decisions affected before correction and fraction requiring fallback under two bounds. Lines join tested precisions. All panels have the same scale.}{fig:precision}

\subsection{A budget-matched margin rule}
For each test fold and head, take the number of deferrals from the interval test. Recheck that many observations in ascending order of $|Z|$, retaining input order for ties. This heuristic uses a batch and its realized budget. It has no residual bound of its own. Across all 980 head, precision and block settings in the main sweep and repartitions it leaves zero disagreements at both the extrema and capped budgets. There is no empirical advantage in remaining flips for the certificates in these tests.

A two-input example separates the guarantees. Let $w=(28,0,-1,1,-4,-4,0,0)$, $b=5$, $k=4$ and $g=2$. Then $s=4$. With $e_j$ the $j$th unit vector, $x=e_5$ gives $Z=R=1$. For $x=6e_3$, $Z=5$ and $R=-1$. The first interval is $[1,1]$ and the second is $[-1,11]$. With one recheck the interval corrects the second case. Ranking by distance to zero spends its only recheck on the first. The verification program evaluates this example separately from the fitted heads.

%% file: sections/07-partitions.tex
\section{How sensitive is the result to the held-out nouns?}\label{sec:seeds}
The result on new nouns could depend on which nouns were held out, so we repeat it with 20 other choices.

\subsection{Twenty additional group partitions}
For each seed from 40 to 59, independently permute the object list and the role list using successive calls to the same generator. Assign each permutation cyclically to five folds. Every test fold contains eight unseen nouns, 256 requests and exactly 128 positives. Refit the head for each training complement. For each seed, pool the five test folds before computing rates. This design changes noun membership while holding the templates, features, class balance and fitting procedure fixed.

\numbersTable{seeds}{Sensitivity across 20 partitions, in percent. The fixed Nouns split in Table~\ref{tab:ref} is separate. All bounds here use $g=16$. The two central order statistics are averaged for each median.}{lrrrr}{Quantity&Bits&Minimum&Median&Maximum}{resplits}

\fig{.96}{splits}{Change in correct requests after restoring the reference, out of 1,280 per partition. Positive values favor the reference. The same partition is used for the two precisions.}{fig:seeds}

\subsection{The sign of the label effect changes}
At four bits the reference gains correct decisions in 13 partitions, ties in one and loses in six. The median change is $+20$ requests, spanning $-32$ to $+71$. At eight bits the reference wins ten and loses ten, with changes from $-8$ to $+8$. The original four-bit change of $-34$ lies below the minimum among these 20 additional partitions. It would be misleading to treat either the original result or the median as a general benefit of rounding or recovery.

High four-bit fallback is much more consistent. Even the smallest value across the additional partitions exceeds 93\% for the extrema test. A shift in noun membership can therefore alter which predictor is more accurate without making the screen selective.

The partitions share the same 40 nouns, sentences and templates. These are sensitivity ranges. They describe variation under the specified regroupings and provide no confidence interval for unseen requests. A population study would need independently sampled vocabulary and scenario families.

%% file: sections/08-progressive.tex
\section{Reading the exact weights bit by bit}\label{sec:prefix}
The second method keeps one exact copy. It reads the most important bit of every weight first, then the next, and stops when the remaining bits cannot change the sign.

\subsection{A signed prefix and an exact stopping rule}
A separate screen duplicates part of the information in the reference. Instead store each integer weight at the smallest common signed width $W$ that covers the head. Use two's complement and group bits by significance across coordinates. Plane one contains the sign bits. With $p\geq1$ planes available, define $h=2^{W-p}$ and
\begin{equation}
 a_{jp}=h\lfloor w_j/h\rfloor,\qquad
 L_p=b+\sum_j x_j a_{jp},\qquad U_p=L_p+(h-1)\sum_j x_j .
\end{equation}
\textbf{Proposition.} The first $p$ planes suffice to compute $L_p$ and $U_p$. The intervals are nested, contain $R$ and collapse to it at $p=W$. For any increasing schedule ending at $W$, the first interval wholly on one side of the threshold gives $D$ exactly.

\emph{Proof.} The sign plane contributes $-2^{W-1}$ times its binary dot product. Each subsequent plane adds its positive place value times another binary dot product. Zeroing the unseen suffix gives $a_{jp}$, including for negative weights because the division rounds downward. Each unseen suffix lies in $[0,h-1]$. Nonnegative features preserve these inequalities. Revealing another bit restricts the allowed suffixes to one half of the previous range for each weight. At full width each suffix is zero. The endpoint tests of Section~\ref{sec:bounds} then prove the decision. \hfill$\square$

The endpoints are attainable if each suffix is unconstrained given the prefix and word width. A particular fitted head has fixed suffixes. The certificate makes no use of additional constraints on them. This construction differs from a rounded symmetric $p$-bit score. In particular, the first four planes of a negative value do not round toward zero.

\numbersTable{prefix}{Earliest certifying depth with a check after every plane. The three count columns are cumulative at the indicated cutoffs. Mean bytes include an eight-byte header and all weights in each read plane.}{lrrrrrrr}{Task&Min $W$&Max $W$&By 4&By 8&After 12&Mean depth&Mean bytes}{prefix}

\subsection{Early decisions and long tails}
The digit heads certify 5,447 decisions by plane four and all but 446 by plane eight. No held-out noun decision is certified by plane four. By plane eight, 1,000 are certified and 280 still need information. Seventeen need more than twelve planes. Stopping every case at a fixed early depth would lose the guarantee.

The archive contains the actual bit-plane stream for all 160 heads. The primary calculation constructs intervals from integer division. A second implementation decodes the stream, accumulates each signed contribution and checks the decisions at every depth. Both traverse all depths for auditing. Early-stop traffic is computed from the first certifying depth.

%% file: sections/09-batches.tex
\section{When does the compressed copy reduce the data read?}\label{sec:traffic}
We call the test with the compressed copy a \emph{screen}. Here we count the bytes of weights that each method reads.

\subsection{Two copies versus one}
Let $S=8+kd/8+4d/g$ be the separate screen size in bytes, with a 32-bit step and bias and two 16-bit extrema per block. Let $P=8+Wd/8$ be the exact packed head, including its header. We consider a complete dense read for one head. If a single request defers with probability $f$, expected weight bytes are $S+fP$. Screening saves reads relative to loading the exact head when $f<1-S/P$. Resident storage for the pair is still $S+P$.

For the four-bit noun screen, $S=392$ and $P=1160$, so the break-even rate is 66.21\%. The observed 98.75\% gives 1,537.50 bytes. At eight bits $S=648$ and the 14.0625\% fallback rate gives 811.125 bytes. The larger screen reads less in total.

\subsection{Sharing a read across requests}
Draw a batch of $m$ distinct rows uniformly from a test fold of size $n$. If $a$ rows need a particular component, its probability of being read at least once is
\begin{equation}\label{eq:batch}
 H_m(a)=1-\binom{n-a}{m}\big/\binom{n}{m}.
\end{equation}
A binomial coefficient is zero when fewer than $m$ rows are available. Replace $f$ by $H_m(a)$ for fallback. For the progressive head, let $a_j$ count rows still undecided after $j$ planes, with $a_0=n$. Expected bytes are $8+(d/8)\sum_{j=0}^{W-1}H_m(a_j)$. We average head-level expectations weighted by held-out decision counts.

\fig{.96}{traffic}{Expected bytes per batch for one head. Each component is loaded once if any request needs it. Screens use $g=16$ and packed fallback. The vertical scales differ.}{fig:traffic}

At batch size four the digit four-bit path already exceeds the exact head, whereas its eight-bit counterpart stays below that head through the tested batch size 16. For nouns, the eight-bit route costs 1,158.71 bytes at four and 1,645.25 at 16. Batch reuse erodes the value of avoiding fallback on individual requests. Appendix~\ref{app:arithmetic} gives the complete comparison. These are logical reads per batch, before accounting for decoding, feature access, caches or runtime overhead.

%% file: sections/10-layout.tex
\section{Comparison with stronger alternatives}\label{sec:layout}
The comparison so far may be unfair to both sides. We now tune the screen on training data and let the exact method skip zero inputs.

\subsection{A screen selected on training inputs}
A fixed 16-weight block can disadvantage a separate screen. For each primary head we evaluate seven precisions from four through ten and six residual choices. Five use extrema with $g=4,8,16,32,d$. The sixth uses $|r_j|\leq\lfloor s/2\rfloor$, an integer radius of $\lfloor s/2\rfloor\sum x_j$ around $Z$, with no extrema metadata. We use the same exact endpoint rule for all 42 choices. For each head we minimize total single-request dense bytes over training inputs and freeze that choice. Ties favor fewer bits and then the smaller block code, with zero denoting no metadata. A second calculation minimizes on the test inputs themselves to give a hindsight lower bound within this family.

\numbersTable{tuned}{Separate screens with packed fallback versus reading the exact head progressively. Counts are fallback decisions. Costs are mean bytes per held-out decision. Hindsight uses the evaluation inputs for selection.}{lrrrrr}{Task&Train count&Train choice (B)&Hindsight count&Hindsight (B)&Progressive (B)}{tuned}

On the noun folds, training selects five or six bits. Hindsight selects eight through ten. In the first fold the training choice defers on 40 of 1,024 training rows and 234 of 256 held-out rows. The training cost model has little warning of the future workload. Checking every plane uses fewer dense bytes than even hindsight screening in all three panels. That ranking depends on access granularity.

\subsection{Skipping weights for zero features}
Place a header outside an aligned payload. For one input, charge eight bytes for the header and $U$ bytes for every distinct touched payload unit of length $U$. In the word layout, concatenate $W$-bit weights in feature order. Read every unit overlapping a nonzero feature's weight. In the plane layout, read units containing bits for active coordinates through the first certifying plane. Both layouts implement the same integer head. Indexing, discovery of active features and gathering are free under this idealization.

\numbersTable{layout}{Mean logical bytes per request. Whole includes the final partially occupied unit. Words and Planes skip units that contain no required bits.}{lrrrr}{Task&Unit (B)&Whole&Words&Planes}{layout}

At byte granularity, direct access to exact words wins on both text splits. At 16-byte granularity the plane layout wins on those same inputs. The identical word costs across the two text splits follow from shared inputs and common 18-bit width. The stopping depths, in contrast, depend on the fitted head.

%% file: sections/11-schedules.tex
\section{Choosing when to test the sign}\label{sec:dp}
Reading bit by bit needs a test after each step, and each test has a cost. We compute the best moments to test.

\subsection{A schedule fitted without test inputs}
An exact implementation can skip some checks. Suppose reading one plane costs one unit and each endpoint test, including the last, costs $\lambda\geq0$ units. Let $a_i$ count undecided inputs after plane $i$ on the calibration set. Use the training fold for calibration. A common schedule for a head is a path from 0 to $W$ with strictly increasing vertices. Given that a check occurred at $i$, a jump to $j>i$ costs $(j-i+\lambda)a_i$ over the calibration set.

\textbf{Proposition.} With $F(0)=0$, the minimum total cost of a schedule ending at $j$ is
\begin{equation}\label{eq:dp}
 F(j)=\min_{0\leq i<j}\{F(i)+(j-i+\lambda)a_i\}.
\end{equation}
\emph{Proof.} Every path to $j$ has a last predecessor $i$. Nested intervals imply that exactly $a_i$ inputs can continue, regardless of earlier checks. Replacing the path to $i$ by its cheapest alternative preserves the last edge's cost. Minimizing over predecessors and applying induction proves the recurrence. \hfill$\square$

The recurrence examines $W(W+1)/2$ edges. We retain the lexicographically first minimizing path. At zero check cost, checking after each plane reads the fewest planes on every input. The positive charges below are scenarios, without calibration to a particular processor.

\numbersTable{sched}{Mean cost in plane units per decision. Every checks each plane, Four every fourth and at the end, Eight at eight and the end, Full only at the end. Fit uses training rows. Best uses test rows in hindsight.}{lrrrrrrr}{Task&$\lambda$&Every&Four&Eight&Full&Fit&Best}{schedule}

\fig{.92}{charges}{Excess mean cost above the best hindsight schedule for the same head and charge. A shorter bar is better. The hindsight schedule is an evaluation benchmark.}{fig:charge}

At $\lambda=4$ the fitted noun schedule costs 17.809 units, above the simple eight-then-full rule at 15.063. The training schedule remains close to hindsight on digits and random requests. The calibration distribution affects efficiency even when it cannot compromise the sign guarantee.

%% file: sections/12-dispatch.tex
\section{What does one fallback cost?}\label{sec:dispatch}
We compare rechecking only the uncertain heads with rechecking all ten, and we calculate the storage that the tighter bound needs.

\subsection{One image, ten decisions}
Write $I_{ih}$ for uncertainty on image $i$ and head $h$. The cost of individual dispatch is $\sum_h(S_h+I_{ih}P_h)$. For a shared second pass replace every $I_{ih}$ by $\max_j I_{ij}$. Their difference is the cost of rereading heads that were already certified. We count a complete packed read whenever a head is invoked. Table~\ref{tab:dispatch} weights every image equally and retains the fold-specific head widths.

\numbersTable{dispatch}{Digit costs at $g=16$. Calls counts uncertain heads. Any counts images with at least one. Front is bytes per screen. The last three columns are mean dense bytes per image for a packed reference, individual fallback and a shared second pass.}{rlrrrrrr}{Bits&Bound&Calls&Any&Front&Packed&Individual&All ten}{dispatch}

With four-bit extrema, all ten screens together occupy 560 bytes. The two dispatchers read 2,322,720 and 3,683,120 bytes over the full workload. Direct packed reads total 2,676,800. The choice of dispatcher alone changes the sign of the saving. Even with the cap, only 32 images avoid a second pass.

\subsection{The information required by a sharp bound}
We store all $g$ sorted residuals as signed 16-bit integers per block for the cap kernel, replacing two extrema. Can an idealized fixed-length code make the same bound cheaper? Consider a field that must represent \emph{every} residual multiset of size $g$ from an alphabet of $A=2\lfloor s/2\rfloor+1$ integer levels. The decoder knows the step, block size and feature cap. It cannot consult the original weights, codes or other blocks.

\textbf{Proposition.} The minimum fixed field width for exact minimum contributions at every feasible mass is
\[
    L=\left\lceil\log_2 \binom{A+g-1}{g}\right\rceil .
\]
The same field suffices for maximum contributions.

\emph{Proof.} Let $B(m)$ be the minimum in Eq.~\eqref{eq:cap}. Then $B(jC_x)-B((j-1)C_x)=C_x r_{(j)}$. The full sequence of minima identifies each sorted residual. The counts of the $A$ levels are nonnegative integers summing to $g$. Placing $A-1$ separators among $g$ identical units gives the stated number of multisets. Distinct multisets require distinct fields. An index into this set represents the sorted list, which also yields maxima in reverse order. \hfill$\square$

This statement concerns a universal fixed field. A joint code that exploits the quantized weights, a model-specific dictionary, variable-length fields, a partial bound or a binary answer for only the observed mass can use different information. We do not time a multiset decoder.

%% file: sections/13-policy.tex
\section{Is keeping every decision useful on real comments?}\label{sec:policy}
The reference can be wrong. On comments labeled by people, we count its mistakes and those of the compressed heads.

\subsection{External labels and a fixed referral rule}
ETHOS contains public social media comments with independently collected crowd annotations \citep{ethos}. We take all 998 rows of its binary file. A score of at least $0.5$ calls for referral. The benchmark asks whether a comment warrants review under this label convention. It does not label the intent of an image request. We do not reproduce comments here.

We encode every overlapping three-byte window of the UTF-8 string after mapping ASCII capitals to lowercase. For byte values $a,b,c$, take the upper 11 bits of $[2654435761(257^2a+257b+c)] \bmod 2^{32}$, setting the corresponding binary feature. Repeated indices count once. This feature map is specific to ETHOS. It permits an exact independent native implementation and retains neither a learned vocabulary nor word order beyond each window.

Before fitting, link rows whose sets of active bins have Jaccard similarity at least $0.8$. Two pairs qualify, leaving 996 connected components. Five shuffled stratified group folds with seed 177 keep components together \citep{sklearn}. This controls one type of overlap. Hash collisions and related comments from shared sources may remain. We have no author or conversation split. Each of five balanced heads uses Section~\ref{sec:design}'s fitting rule. Integer rounding of these fitted parameters changes no held-out signs. All five reference widths are 18 bits.

\subsection{Count class errors against labels}
\numbersTable{labels}{Each miss is a positive label routed negative. Each extra is a negative routed positive. Percentages use positives and negatives separately. Flips compare the method with its integer reference. Strict and Omit ties change evaluation labels only.}{llrrrrrrrr}{Set&Method&$n$&Pos.&Miss&Extra&Miss \%&Extra \%&Correct&Flips}{labels}

On unseen nouns, restoring the reference after four-bit rounding adds 90 misses and avoids 56 extra routes. Their difference explains the loss of 34 correct answers. In 36 of 40 noun groups all 32 requests defer under the four-bit extrema rule. The observations within each group share a target. Per-request counts describe this workload, without implying 1,280 independent tests of noun transfer.

On ETHOS, restoration after four-bit rounding avoids eight misses and adds four extra referrals. Restoring the tuned raw head loses three correct answers. Four-bit extrema defer 871 times and the cap defers 857 times. None of these counts establishes that the reference is a satisfactory moderator.

Exactly 74 items have annotation score $0.5$. Relabeling those as negative (Strict) or omitting them (Omit ties) changes the apparent error profile. We hold the fits and predictions fixed. New training labels could also change the fit, an effect this sensitivity analysis does not estimate.

%% file: sections/14-baselines.tex
\section{Do the tighter bound and the guarantee pay off?}\label{sec:compare}
We compare the tighter bound with the simpler one, and the guaranteed method with a rule that rechecks the scores closest to zero.

\subsection{Do the avoided reads pay for the bound?}
For one decision the change from extrema to cap costs $M_C-M_E-(I_E-I_C)P$ bytes, where $M$ denotes metadata and $I$ indicates fallback. We evaluate two cap fields. Sorted uses $2d$ bytes. Rank uses $\lceil (d/g)L/8\rceil$ bytes from Section~\ref{sec:dispatch}, with rounding once per head. The coefficients, intercept and step are shared across the comparison. We assume a dense read of the entire field, even for small masses. The native cap kernel in Section~\ref{sec:kernels} can read just the ends it needs.

\numbersTable{meta}{Mean metadata bytes per head decision at $g=16$. Saved counts packed fallback bytes avoided by tightening. The last two columns subtract those savings from the extra metadata. Positive means a higher total cost than extrema.}{lrrrrrrr}{Task&Bits&Extrema&Sorted&Rank&Saved&Net sorted&Net rank}{meta}

The sign remains positive in all 130 head--precision comparisons, including the five moderation heads. For four-bit digits the additional 112 sorted bytes avoid only 30.39 bytes of fallback per decision. Reducing storage to the rank field still leaves 38.17 extra bytes. This comparison does not price the work of decoding an index.

\subsection{Does the certificate improve on a margin rule?}
We repeat the 42-choice search in Section~\ref{sec:layout} on each ETHOS training fold. All select seven bits. Four use a scalar bound and one uses one block. For every workload, use the selected approximate score and compare the exact screen with two heuristics.

\key{Matched} For each head choose the smallest absolute scores up to the realized number of test deferrals. Break ties by original row index. This grants knowledge of a test batch and its budget. \textbf{Calibrated.} Take the training deferral count, find the corresponding absolute-score cutoff on training rows, and apply it inclusively to held-out rows. A zero training budget disables rechecking. This version can run online. Its test budget can drift.

\numbersTable{margin}{Tuned raw sign disagreements, certificate calls and heuristic results. Matched makes the same number of calls as the certificate. Shared counts the intersection. Left counts residual disagreements with the integer reference.}{lrrrrrrr}{Task&Decisions&Raw&Calls&Shared&Matched left&Cal. calls&Cal. left}{margin}

The matched rule leaves zero disagreements throughout, despite different choices. On nouns, the calibrated rule rechecks 507 requests and misses 37 disagreements. The certificate remains exact by construction. Its observed advantage depends on which information the baseline receives.

%% file: sections/15-kernels.tex
\section{How we timed the methods}\label{sec:kernels}
Counting bytes does not give speed. We therefore wrote each method as a compiled program and timed it.

\subsection{What runs in the timed region}
We implemented a single-thread C++17 harness on Linux x86-64. The guest reports an Intel Xeon Platinum 8573C. We compiled with GCC 14.2.0, \file{-O3} and \file{-mpopcnt}, pinned to virtual CPU 0 and repeated the experiment in a fresh process on virtual CPU 1. These placements share a host environment. We cannot identify separate physical cores or control neighboring workloads. Each text call starts from a comment's bytes. Each digit call starts from the 64 public counts and evaluates the full ten-head vector. Neither path includes disk access, model construction or an application UI.

Every scoring method builds the same features once per input. The text encoder produces a dense byte vector, a list of active indices and a bit mask. The digit path copies counts and identifies nonzeros. This common interface permits a paired comparison. A specialized deployment might omit some of this preparation.

\key{Direct} Dense and active loops use signed 32-bit coefficients or packed signed words. Packed extraction copies four bytes at the first overlapping byte, shifts, masks and sign extends. Each payload has three guard bytes for its final load. The guard and in-memory containers are outside the idealized sizes in Section~\ref{sec:traffic}.

\key{Planes} Each step intersects 64-bit masks and counts set bits for binary features. Digits require weighted bit accumulation. Both paths check after every plane. The native mask places the first coordinate at the low end of each word. The original stream uses the opposite bit order within bytes. We check that both represent the same signed weights and give the same stopping depths.

\key{Screens} Four-bit extrema and cap read dense codes at $g=16$. Both use an active packed fallback. The digit all-head variants evaluate all screens, then rerun all heads if any deferred. The selected screens in these two workloads need just the input mass and active codes for their scalar or one-block bounds. The margin kernels use those same approximate codes. Matched times only a comparison against the previously computed cutoff and last tied index, excluding the cost of determining its test budget and ordering the batch. Calibrated needs only the training cutoff.

\subsection{How we compare timings}
For each dataset and CPU, 21 rounds use a common shuffled input order within a round. We shuffle method and condition pairs as units. A warm sweep follows one untimed pass. A flushed call follows explicit cache-line flushes of the current fold's model arrays, head objects and raw input, then a fence, outside the timer. This targets data residency, without imitating a cold application launch or establishing a particular cache-miss count. The head-only text control prepares features immediately before the timer.

We time one call with a monotonic raw clock and retain every duration. A timer control measures the empty path. An unpack control writes every decoded coefficient to a volatile array. The encoder control produces features without scoring. These timings are reported separately, without subtraction. Every timed output must match its saved trace, including the fallback mask and total prefix depth. The Python checker independently reconstructs those traces.

We report medians of the 21 within-round medians and, separately, medians of the within-round nearest-rank 95th percentiles. Ratios use paired round medians. Repeating these inputs measures runtime variation on one host. It does not add independent labeled examples.

%% file: sections/16-latency.tex
\section{Which method is fastest?}\label{sec:latency}
The fastest exact method is the simplest: 32-bit weights with zero inputs skipped. The order of the others depends on whether the weights are already in the processor cache.

\subsection{The order changes with the cache}
\numbersTable{cpu}{Measured nanoseconds per comment or ten-head digit image on virtual CPU 0. W and F denote warm and flushed. H50 excludes text encoding. The first three rows are controls. A dash means the condition was not run.}{lrrrrrrrr}{&\multicolumn{5}{c}{ETHOS}&\multicolumn{3}{c}{Digits}\\\cmidrule(lr){2-6}\cmidrule(lr){7-9}Method&W50&W95&F50&F95&H50&W50&W95&F50}{cpu}

On warm text calls, planes appear attractive against the dense packed implementation (516 versus 3,412 ns). Skipping zeros reverses this comparison at the median. Active packed words need 486.5 ns. The ordering changes again after flushing, where planes take 1,312.5 ns and active packed words 1,486.5 ns. At the warm 95th percentile, planes already have a lower value than active packed words. Choosing an operating metric matters.

\fig{.96}{crossover}{Within-round ratio of median ETHOS times including encoding. A value below one favors planes. Squares denote flushed data. Both runs use the same order seed. Every point, including the low warm ratio on virtual CPU 1, is retained.}{fig:cross}

The warm median ratio exceeds one on both CPUs. The first run favors planes in zero of 21 warm rounds, the repeat in one. Planes win all 21 flushed comparisons in each run. Active int32 has the lowest median of the exact methods in both states on both placements. Appendix~\ref{app:timing} gives the paired ranges.

\key{A second host} On 25 December 2026 we repeated the 21-round protocol on another virtual host, a 2.10~GHz Xeon guest with GCC 13.3.0. This was our own rerun of the same code and inputs. All native outputs again matched the saved predictions. Active int32 kept the lowest median of the exact methods in both states. Planes took 457 ns against 444.5 ns for active packed words in warm sweeps, with a median paired ratio of 1.030 and five wins in 21 rounds. After flushing they took 1,543.5 ns against 1,811 ns and won all 21 rounds. Two comparisons near parity changed sides. The tuned screen, slightly faster than planes in warm sweeps on the first host, was slower on the second (paired ratios 0.995 and 1.033). Without text encoding, planes moved from slightly slower than active packed words to slightly faster (1.046 and 0.947). These differences should not be read as stable rankings. The archive holds every duration in \file{data/second_host}.

%% file: sections/17-discussion.tex
\section{Implications and limits}\label{sec:discussion}
Reading less data does not always save time. On digits, dispatching uncertain heads takes 1,627 ns warm versus 1,828 ns for a shared rerun. A single active packed pass takes 712 ns and active int32 takes 352 ns. The planes kernel multiplies by pixel counts and takes 2,876 ns. 
\subsection{What a system actually reads}
Table~\ref{tab:ops} reconstructs requested weight operands from the C++ loops, actual masks and depths. An int32 load and a packed extraction each request four bytes. A plane requests $d/8$ bytes. A cap evaluation visits both ends of a sorted block for $\lceil m_G/C_x\rceil$ ranks per end. Repeated addresses count again. We exclude headers, input features, indices, control data and stores. Actual traffic may differ through reuse or compiler optimization.

\numbersTable{ops}{Fallback head calls, prefix endpoint tests and mean weight operand bytes per complete input on the measured paths. Counts cover one pass. Prefix tests include the final decision. These are application-level operations, without a hardware-counter interpretation.}{lrrrrrr}{&\multicolumn{3}{c}{ETHOS}&\multicolumn{3}{c}{Digits}\\\cmidrule(lr){2-4}\cmidrule(lr){5-7}Method&Calls&Tests&Bytes&Calls&Tests&Bytes}{ops}

Active int32 and active packed ask for the same total operand bytes under this convention. Their address distributions and decoding costs differ. On ETHOS the packed reference occupies 4,616 logical bytes per head against 8,196 for unpacked int32. A smaller stored model may be worth some latency, but our warm timings do not support a speed gain over active int32.

\subsection{Resource measurements and missing evidence}
The guest reported process resident high-water marks of 2,332 KiB for text and 2,456 KiB for digits in each run, from \file{VmHWM} after the replay. These are whole-harness values with all formats present together. They cannot distinguish per-method memory use. The larger \file{getrusage} high-water reading can include the launching process's earlier footprint and is retained separately. No energy interface was exposed. User-space hardware event probes for branch instructions and cache misses failed. We therefore have no direct observations of joules, physical traffic, branch misses or throttling. The flushed path cannot substitute for any of them.

For a target device, measure each format in its own process, with the production encoder and an actual review action. Synchronize energy and memory-controller counters to the inference region. Record device model, thread settings, accelerators, thermal state, batch size, first launch, steady state and fallback failure handling. A phone, a neural encoder and a generative renderer were outside this experiment.

\subsection{Conclusion}
A classifier can be compressed without changing any decision, but this saves work only under some conditions. On our small and sparse workloads, a simple exact program that skips zero inputs was faster than every method with compressed weights and a guarantee. Checking one uncertain head at a time read less data than the exact weights, while checking all heads together read more. The tighter error limit never paid for its own storage. We therefore suggest comparing any such method with a simple exact program first. A guarantee is worth its cost when an application must not change a decision that was already approved. It does not make the decision right. The exact classifier missed 186 of 433 positive comments, and keeping its decisions keeps those misses. Our data cover comment moderation and a constructed routing rule. They say nothing about consent, age or the prevention of harmful images.

%% file: sections/end-matter.tex
\section*{Data and code}
The replication package, with the inputs, analysis code and recorded results behind every table and figure, is attached to this arXiv record as ancillary files. It holds derived features of the ETHOS comments and no comment text.

\section*{AI Use Disclosure}
The authors used Claude (Anthropic) to develop and execute analysis code, repeat the timing study on a second host, check mathematical calculations and references, and assist in drafting and editing the manuscript. The authors reviewed the resulting code, analyses, experimental results, and manuscript and take full responsibility for the accuracy, integrity, and conclusions of the work.

%% file: sections/references.tex
\begingroup
\setlength{\bibsep}{9pt}

\endgroup

%% file: sections/A-arithmetic.tex
\section{Storage and access arithmetic}\label{app:arithmetic}
\subsection{What is stored}
An unpacked integer head uses $4d+4$ bytes at 32 bits per coefficient and bias. For the packed reference, the first four bytes hold the signed bias in little-endian order. One byte stores $W$ and three are zero. Planes follow in decreasing significance. The first coordinate occupies the most significant bit of each plane's first byte. Since $d$ is divisible by eight, the record length is $P=8+Wd/8$. The two text layouts use the same eight-byte accounting convention. For the separate screen we count the ideal packed codes, two 32-bit fields and two signed 16-bit residuals per block. We check that each stored residual fits. The separate representation must also retain a fallback head.

\numbersTable{blocks}{Four-bit screening by block size. Screen bytes exclude the reference. E is the extrema deferral rate. C is the capped rate and would need additional information beyond the listed screen.}{lrrrrr}{Task&Block&Screen (B)&E count&E (\%)&C (\%)}{blocks}

\numbersTable{batch}{Dense logical bytes per head and batch from Eq.~\eqref{eq:batch}. Screen columns include packed fallback with $g=16$. Progressive evaluation checks after every plane.}{lrrrrr}{Task&Batch&Exact&4-bit screen&8-bit screen&Progressive}{traffic}

A smaller block can be counterproductive. For four-bit nouns, reducing $g$ from 16 to four adds 384 bytes even before reading the fallback. It avoids only 100 additional fallbacks in 1,280. The average saving on reference reads is $1160(100/1280)=90.625$ bytes. The net change is an increase of 293.375 bytes per request.

%% file: sections/B-audit.tex
\section{Numerical checks and worked examples}\label{app:audit}
\subsection{Tracing a real disagreement}
Use the digit head for class 1 in fold 0, with feature row 1495 using zero-based indexing. Its label is positive. The integer reference is $27{,}248$ but the four-bit score is $-307{,}366$. With $g=16$ the extrema interval is $[-2{,}792{,}770,1{,}746{,}691]$. It crosses zero, so the policy evaluates the reference and restores the route. In progressive evaluation, this row first resolves at plane 11. For row 1633 in the same fold the direction reverses. The four-bit score is $41{,}318$, the reference is $-146{,}003$ and the first certifying depth is nine. Both cases appear in \file{results/cases.csv}.

\subsection{Arithmetic limits}
The maximum absolute integer weight over the 160 initial heads is 142,161 and the maximum absolute bias is 2,368,425. The signed widths range from 17 through 19. We use signed 64-bit intermediates. Even a conservative bound on the absolute value of a prefix score using the largest width, 512 features and a cap of 16 is $2{,}368{,}425+512\cdot16\cdot 2^{18}$, below $2^{63}$ but above the positive signed 32-bit limit. This combines extremes from different tasks and is a sufficient range check. It gives no evidence of an observed 32-bit overflow.

The half-step rule of Table~\ref{tab:screen} defers if $2|Z|\leq s\sum_j x_j$, including both ties. The integer version in the tuned screen instead uses $\lfloor s/2\rfloor$ per unit of mass and tests the exact threshold convention. The former may defer at a lower endpoint of zero. Keeping these rules separate preserves comparability with our first calculation.

\subsection{Verification routes}
\begin{enumerate}
\item Rebuild the features, fold assignments and fits. Compare the rounded parameters with the stored integers. Recompute all signs from the archived unrounded parameters as an additional check.
\item Recompute the quantizer using division with remainder. Sum the bounded contributions one residual rank at a time. Enumerate all $5^3$ length-three residual vectors over $-2,\ldots,2$ with features in $\{0,1,2\}$. Compare the analytical endpoints against all feasible allocations at each mass from zero through six, giving 875 checks.
\item Read the sign plane and subsequent binary planes from the packed file. Reconstruct the exact weights and each prefix decision. Verify the forward schedule optimization using a backward recurrence and score the selected path using each individual stopping depth.
\item Recompute the probability of needing a component from the product of sequential no-hit probabilities. Check the sparse cost by scanning transfer units instead of marking them from active coordinates. Recompute all 2,520 candidate screen costs and both selections per primary head.
\end{enumerate}

The algorithms agree on the original 318,090 evaluations of a decision under a precision and block setting, excluding the separate tuning grid. This count includes repeated inputs, heads and partitions. It is a check of the implementation, without an interpretation as a sample size for a failure-rate confidence bound.

%% file: sections/C-reproducibility.tex
\section{Reproducing the experiment}\label{app:reproduction}
\subsection{Replay and refit}
Use Python 3.12, the pinned packages in \file{requirements.txt} and pdfLaTeX. From the extracted \file{study4/} directory run
\begin{quote}\small\ttfamily
python3 reproduce.py -{}-refit -{}-pdf -{}-out ../study4-rebuilt
\end{quote}
Supply a new directory. The archive contains the digit counts, neutral requests, derived ETHOS features, split assignments, fitted parameters, six extracts of our first experiment and both raw timing runs. This command checks the manifest, refits the 160 original and five additional heads, verifies integer weights, recomputes decisions and rebuilds the paper. Omitting the refit option uses stored parameters. Omitting the PDF option avoids a TeX dependency. These steps work offline after installation. They summarize the archived timings without requiring identical processor speeds.

\subsection{Source and measurement checks}
We do not distribute raw ETHOS comments. They can include abusive language. See the data register for the authors' public file, attribution and checksum. The binary source contains 998 rows with semicolon delimiters. The optional command \file{python3 corpus.py ../ethos.csv} validates the source digest, recreates the feature file, rebuilds the similarity groups and compares every row. Keep the source in its original encoding. The included numeric features could still be sensitive. We make no claim of anonymity.

On compatible Linux x86-64 hardware with GCC, collect a separate run with a new output folder and an available CPU number. For example, from the same directory run
\begin{quote}\small\ttfamily
python3 measure.py ../ethos.csv ../fresh -{}-cpu 0\\
python3 timing.py ../fresh
\end{quote}
The first command compiles the native kernels and checks the generated features. The second compares trace predictions, masks and depths with the integer analysis and summarizes the new timers. Use a second new folder for another placement. Fresh durations will differ. The timing logs and environment records used here are immutable comparison inputs in the replication archive.

\subsection{What is verified}
Our first experiment contains 1,280 requests, 60 integer heads, 20,530 primary predictions, 600 head runs, 30 pooled rows and 200 regrouping rows. Its digit balanced accuracy averages head scores (97.17\%). Table~\ref{tab:ref} pools predictions first (97.18\%). The independent sign checks cover all 318,090 original trials. The extension checks 21,528 head decisions, including 20,530 reused cases. A separate streaming calculation reevaluates every timing sweep and paired ratio. Repeated measurements have no role in the label denominators.

The clean replay compares 29 result CSVs, the original bit-plane stream, 18 table bodies and four plot inputs, then regenerates five plots. Font and backend versions may change PDF bytes. Check input order, unrounded coefficients and integer rounding before diagnosing downstream disagreements. Keep new observations separate from the frozen records. No external laboratory replication is claimed.

%% file: sections/D-timing.tex
\section{Paired timing checks}\label{app:timing}
\subsection{How stable is the ordering?}
For each round $r$, let $T_{rm}$ be the median over inputs with method $m$. Take the minimum, median and maximum over the 21 values $T_{ra}/T_{rb}$ for each comparison. The ratio of marginal medians need not equal the median of paired ratios. A win is a strict inequality for the numerator. Each ratio preserves the order of the input stream within a round, although methods run at different times.

\numbersTable{ratios}{Ratios of paired round medians, including preparation. Lower than one favors the first implementation. CPU 1 repeats the benchmark on the same virtualized machine. The comparisons are descriptive and share inputs.}{rll lrrrr}{CPU&Set&Numerator / denominator&State&Min&Median&Max&Wins}{ratios}

The active packed comparison is sensitive to the treatment of data residency, while the advantage of per-head extrema dispatch over an all-head rerun persists in every round. Warm tuned and matched medians are close. This comparison gives the margin path its test-derived threshold for free. It omits the retrospective sorting needed to construct that threshold. No conclusion about prospective calibration follows from it.

\subsection{Timing records and dependence}
The study retains $998\times 35\times21$ timed text calls and $1{,}797\times27\times21$ timed digit calls per placement. The totals include controls. Text contributes 13 warm, 12 flushed and 10 head-only paths. Digits contribute 14 warm and 13 flushed paths. A separate untimed trace records the output vector, the executed fallback mask and the sum of prefix depths. The timed pass asserts equality on each call. The two placement traces agree exactly.

The harness uses a single pseudorandom stream per process initialized with 90177. The second placement repeats the order to test sensitivity to placement and run time together. It supplies no independent draw of texts or images. The checks cannot identify causes for individual slow rounds. The archive retains every raw duration, slot, input index, and the within-round total and quantiles required for other summaries. Timer overhead, preemption and frequency changes remain part of the measured distributions.